\documentclass{article}
\ifdefined\pdfpagewidth\pdfpagewidth=8.5in\pdfpageheight=11in\fi
\usepackage{ijcai27}
\usepackage{times}
\usepackage[T1]{fontenc}
\usepackage[utf8]{inputenc}
\usepackage{microtype}
\usepackage{url}
\usepackage[hidelinks]{hyperref}
\usepackage[small]{caption}
\usepackage{graphicx}
\usepackage{amsmath}
\usepackage{amssymb}
\usepackage{amsthm}
\newtheorem{proposition}{Proposition}
\usepackage{booktabs}
\usepackage{array}
\usepackage{xcolor}
\usepackage{tikz}
\usetikzlibrary{arrows.meta,positioning,fit,calc}
\usepackage{pgfplots}
\pgfplotsset{compat=1.16}
\ifdefined{/TemplateVersion (IJCAI.2027.0)}\fi
\definecolor{cA}{HTML}{2A78D6}
\definecolor{cB}{HTML}{EB6834}
\definecolor{cC}{HTML}{1BAF7A}
\definecolor{ink}{HTML}{4A4A46}
\newcommand{\pp}{\,pp}

\title{Xatu: Robust One-Turn Search and Two-Scale Adaptation\\for Best-of-Three Pok\'emon VGC}
\author{
    Xin Li
    \emails
    yexun3xiao@gmail.com
}

\begin{document}
\maketitle

\begin{abstract}
Many competitive settings pit the same two players against each other repeatedly, both within a short match series
and across rematches on an online ladder. We study how far a \emph{lightweight} agent can go in Pok\'emon VGC, a
simultaneous-move, stochastic, imperfect-information doubles game played in best-of-three (Bo3) sets, where
existing strong agents train for hundreds of GPU-hours and treat every game independently. Our agent, Xatu, pairs a
small policy cloned from human Bo3 games (1.4 GPU-hours on a single consumer GPU) with two lightweight laptop-CPU
mechanisms: (1) a \emph{robust one-turn matrix-game search} that anchors choices to the cloned prior while guarding
against the opponent's worst plausible reply—carrying a formal safe-exploitation guarantee—and (2) \emph{two-scale
adaptation} that tracks opponent behavior and hidden parameters across both games of a set and repeated matches.
In controlled multi-team evaluations, Xatu outperforms classical game-theoretic baselines (Pure Nash equilibrium
and Restricted Nash Response) as well as ablations without cover or adaptation, and a domain-independent noisy
matrix-game benchmark reproduces the same ranking outside Pok\'emon. On the public ranked
ladder, our pre-registered 225-set runs on fresh accounts reached the top 1\% of ranked accounts, with our final
configuration winning 75.6\% of its sets. Against six invited tournament experts up to a World Championships top-8
finisher, our frozen agent won 12 of 18 mirror sets and every three-set series.
\end{abstract}

\section{Introduction}
In many real-world strategic interactions, agents do not face anonymous one-shot adversaries; they face the same
opponent repeatedly at two distinct time scales. Within a short series—such as a best-of-three esports match or a
heads-up poker session—each game reveals information about the opponent's hidden preferences and tactical plan.
Across series—such as rematches on a public ranked ladder or repeated negotiations—recurring opponents remember
what worked before and actively adjust to exploit predictable play.

Pok\'emon Video Game Championships (VGC) offers a rich, realistic testbed for this setting. It is a two-versus-two,
simultaneous-move, stochastic game with imperfect information, played on a public online ladder and at an annual
World Championship. Its official best-of-three (Bo3) format reveals both sides' six-unit rosters (species, items,
moves, and abilities) before game 1, narrowing hidden information to unit selection (which four of six units are
brought and which two open the game), hidden trainable stat allocations, and tactical intent. Because the same two
players meet up to three times consecutively, series dynamics are prominent: across over 100{,}000 human Bo3 games,
the loser of a game changes its opening pair in roughly three quarters of next games, compared with half for the
winner. Yet existing VGC agents treat each game as an isolated one-shot contest, and the strongest require hundreds
of GPU-hours of large-scale self-play (Table~\ref{tab:prior}).

We ask a complementary question: \emph{how strong can a lightweight agent become when trained on a single consumer
GPU and run in real time on a laptop CPU?} Making a shallow, low-compute agent work in a
complex repeated game exposes two fundamental failure modes. First, shallow search over a learned value head
suffers from estimation noise and the \emph{optimizer's curse}: solving a truncated local matrix game or taking a
greedy maximum frequently shifts weight onto spuriously overestimated actions that collapse against a strong
counter-move. Second, exploiting an opponent model is dangerous against adaptive adversaries: a deterministic best
response can be read and punished if the opponent changes lines between games or across rematches.

We introduce Xatu, an agent built around two tightly coupled ideas that address both failure modes
together. First, \emph{robust one-turn search}: at each decision, a small cloned policy proposes the most likely
joint actions for both sides, rolls every pair forward for one turn in the exact game engine, and solves the
resulting zero-sum matrix game with regret matching$^+$. Rather than sampling the noisy equilibrium directly or
optimizing raw expected value, Xatu anchors decisions to the cloned human prior via a margin rule and scores each
candidate with a \emph{cover} term that blends expected payoff with the worst case over \emph{plausible} opponent
replies. This rule acts as a plausibility-restricted, prior-anchored single-step analogue of Restricted Nash
Response \cite{rnr}, and admits a simple safe-exploitation bound (Proposition~\ref{prop:cover}). Second,
\emph{two-scale adaptation}: within a set, learned memory tokens condition the policy on earlier games while
observed move order and damage narrow a posterior over hidden stat allocations; across games and rematches, a
hierarchical back-off record transfers behavioral evidence from exact positions to species patterns to general
habits, while equilibrium-weighted mixing prevents repeat opponents from reading deterministic choices.

\paragraph{Contributions.}
\begin{itemize}
\item \textbf{Plausibility-restricted robust one-turn search}: a lightweight matrix-game decision rule combining
prior anchoring with a worst-case \emph{cover} term and a formal safe-exploitation bound
(Section~\ref{sec:search}). Across multi-team VGC evaluations and a synthetic noisy matrix-game benchmark, it
consistently beats Pure Nash equilibrium, Restricted Nash Response, and unprotected expected-value search
(Section~\ref{sec:results}).
\item \textbf{Two-scale opponent adaptation}: an integrated mechanism spanning within-set learned memory,
hidden-parameter inference, hierarchical cross-set behavioral tracking, equilibrium-weighted mixing, and adaptive
team selection (Section~\ref{sec:adapt}). Learned set memory doubles unseen game-2/3 opening prediction accuracy,
and disabling adaptation as a whole causes a large, consistent drop across recurring and learning opponents.
\item \textbf{Rigorous three-level evaluation}: controlled simulator leagues including bot emulators and online
learning opponents; four pre-registered fixed-length runs on fresh ladder accounts with full analysis of the
bot-separated ecosystem; and open-sheet mirror matches across three teams against six invited tournament experts up
to a World Championships top-8 finisher (Section~\ref{sec:ladder}).
\item \textbf{Low-compute reproducibility and full negative results}: 1.4 GPU-hours per policy model and laptop-CPU
inference throughout, with every design choice governed by pre-written decision rules and all 20 unsuccessful
experiments (including self-play PPO and expert iteration) documented in Appendix~G.
\end{itemize}

\section{Related Work}
\begin{table}[t]
\centering\footnotesize
\setlength{\tabcolsep}{2pt}
\resizebox{\columnwidth}{!}{%
\begin{tabular}{lllc>{\raggedright\arraybackslash}p{2.75cm}}
\toprule
agent & format & approach & set & against people \\
\midrule
Pok\'eLLMon & singles & LLM prompting & -- & ladder 49\%, invited 56\% \\
Pok\'eChamp & singles & LLM+minimax & -- & ladder, Elo 1300--1500 \\
Metamon & singles & offline RL & -- & ladder, top 10\% \\
VGC-Bench & doubles & BC, self-play & -- & one fixed team: beat a pro in mirror matches \\
PokaiTrainer & Bo3 & belief search & -- & 2${\times}$75 ladder sets: 58.7\%, 60.0\%; Elo 1350--1400 \\
\textbf{Xatu} & Bo3 & BC + search & \checkmark & 3${\times}$225 sets (up to 75.6\%, end Elo 1555 / top 1\%, peak 1612); experts 12--6 (6/6 series) \\
\bottomrule
\end{tabular}%
}
\caption{Pok\'emon agents, as each paper reports. Set: play uses what the same opponent did in earlier games and
sets. Training compute: PokaiTrainer about 265 GPU-hours, Metamon days on eight GPUs, Xatu 1.4 GPU-hours per policy.}
\label{tab:prior}
\end{table}

\paragraph{Pok\'emon agents.} Large-language-model agents play singles battles via prompting, retrieval, and
minimax lookahead \cite{pokellmon,porimon,pokechamp}; offline reinforcement learning on large replay corpora
reaches strong human levels in singles \cite{metamon}; and the Pok\'eAgent Challenge benchmarks both paradigms
\cite{pokeagent}. For doubles, VGC-Bench \cite{vgcbench} introduces behavior-cloning and self-play baselines across
many teams, whose strongest single-team agents beat a professional player in mirror matches on that fixed team.
The closest prior work, PokaiTrainer \cite{pokaitrainer}, adapts Student of Games to Bo3 VGC: each decision is
formulated as a Bayesian matrix game over which four units the opponent brought, solved with linear CFR in a Rust
re-implementation of the engine (about 99\% parity) and trained through 32 rounds of self-play (about 265
GPU-hours). It reports two 75-set ladder runs on the previous regulation (58.7\% and 60.0\%, Elo settling at
1350--1400). PokaiTrainer carries its stat-point posterior across games of a set but plays each game as a fresh
equilibrium without tracking opponent choices, and optimizes single-game rewards. Outside the academic literature,
hobbyist self-play bots have reached rank 1 on single-game (Bo1) and singles ladders prior to bot separation
\cite{mikumiku,missingno}, though none has been reported to defeat top players across multiple teams in direct Bo3
matches (Table~\ref{tab:prior}).

\paragraph{Search and safe exploitation.} Deep tree search with neural priors \cite{alphazero}, along with public
belief-state search in ReBeL and Student of Games \cite{rebel,studentofgames}, targets deeper lookahead. We instead
use a shallow one-turn simultaneous-move search solved with regret matching$^+$ \cite{rmplus}, investing in exact
simulator transitions, robust scoring against noisy values, and cross-game opponent tracking. Our cover term
connects directly to Restricted Nash Response \cite{rnr} and safe opponent exploitation \cite{ganzfried2015}, which
balance exploiting an opponent model against bounding worst-case exploitability, while our cross-game record
instantiates hierarchical fictitious-play-style learning \cite{fudenberg1998} over short stochastic series.

\section{Background}
\paragraph{The game and format.} Pok\'emon VGC combines simultaneous joint moves, hidden information, stochastic
outcomes, and pre-game team selection (situated against Chess, Go, Poker, StarCraft II, and Dota 2 in Appendix~B).
Its open-source community simulator, Pok\'emon Showdown \cite{showdown}, hosts competitive ladders; the three most
recent regulations yielded 946{,}850 public replays. We study the ranked open-sheet Bo3 format of Regulation M-C.
Before game 1, both players see each other's six-unit roster (species, items, moves, abilities, natures). For each
game, each player privately selects four units to bring and two to deploy first (\emph{leads}); each turn, both
sides simultaneously pick an action for each of their two active units (a move with target, a switch, or a
once-per-game Mega Evolution). Trainable stat allocations (\emph{spreads}), which govern move order and damage,
remain hidden. Winning two games wins the set.

\paragraph{Ratings and ladder bot separation.} Showdown maintains Elo (starting at 1000, sensitive to recent sets),
Glicko-1 \cite{glicko} ($r \pm \mathrm{RD}$), and GXE (expected win rate against a random ladder account, derived
from Glicko-1; Appendix~B). Because Elo fluctuates
with recent streaks and decays daily above 1400, we read all three ratings immediately after each pre-registered
run's final set and also report a \emph{performance rating}: the Elo at which opponents' ratings predict our
observed wins. Crucially, on 20 October 2026 Showdown separated registered bots from general human matchmaking
\cite{psbots,missingno}: a registered bot matches only other bots and humans who explicitly opt in (whose ratings
are unaffected), and appears on the leaderboard only when ``show bots'' is toggled on. Post-separation bot ratings
therefore reflect strength within a recurring bot-heavy pool rather than percentile rank on the full human ladder.

\section{Method}
\label{sec:method}
\begin{figure*}[t]
\centering
\begin{tikzpicture}[
  node distance=3.2mm and 4.2mm,
  box/.style={draw=ink, rounded corners=2pt, align=center, font=\scriptsize, minimum height=10mm,
              inner sep=2.5pt, text width=#1},
  box/.default=19mm,
  side/.style={box=#1, fill=cA!8},
  side/.default=24mm,
  arr/.style={-{Latex[length=1.5mm]}, draw=ink, semithick}]
\node[box] (state) {public state,\\games so far in the set};
\node[box, right=of state] (pol) {cloned policy\\(4.6M parameters)};
\node[box, right=of pol] (topk) {top-$k$ joint actions\\for each side};
\node[box=22mm, right=of topk] (cells) {$k{\times}k$ cells, each played\\one turn in the simulator};
\node[box, right=of cells] (val) {value head\\$\to$ payoff matrix $P$};
\node[box=17mm, right=of val] (rm) {RM$^+$\\$\to$ reply $y$};
\node[box=20mm, right=of rm] (pick) {cover $c$, margin $m$\\$\to$ our action};
\node[side, below=4.5mm of cells] (sp) {stat-point bounds from\\move order and damage};
\node[side=27mm, below=4.5mm of rm, xshift=-5mm] (book) {opponent record (3 layers,\\back-off): $y \to y'$};
\node[side=21mm, below=4.5mm of pick, xshift=3mm] (mix) {mixing within $m$\\vs.\ met opponents};
\node[side=52mm, below=4.5mm of pol, xshift=6mm] (set) {\textbf{the set, not the game:} after every turn, what this\\opponent did in games 1--3 and in earlier sets\\updates the shaded parts};
\draw[arr] (state) -- (pol);
\draw[arr] (pol) -- (topk);
\draw[arr] (topk) -- (cells);
\draw[arr] (cells) -- (val);
\draw[arr] (val) -- (rm);
\draw[arr] (rm) -- (pick);
\draw[arr] (sp) -- (cells);
\draw[arr, dashed] (set) -- (sp);
\draw[arr] (book.north) -- ++(0,2.2mm) -| ($(pick.south)+(-5mm,0)$);
\draw[arr] ($(pick.south)+(4mm,0)$ |- mix.north) -- ($(pick.south)+(4mm,0)$);
\end{tikzpicture}
\caption{One decision. White boxes: per-decision $k\times k$ search (cloned policy proposes top-$k$ joint actions;
exact simulator rolls each pair 1 turn; RM$^+$ + cover + margin picks our action). Shaded boxes: persistent
two-scale adaptation updated after every turn and carried across games and sets.}
\label{fig:overview}
\end{figure*}
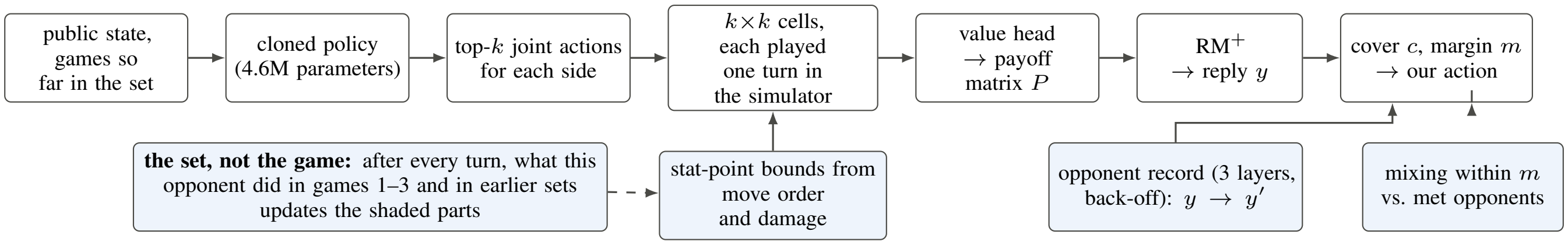

Xatu builds two complementary mechanisms on top of a lightweight cloned policy (Figure~\ref{fig:overview}; full
pseudocode in Algorithm~1, exact network architecture, and formulas in Appendix~A).

\subsection{Cloned policy and value network}
\label{sec:bc}
A 4-layer pre-norm Transformer encoder (width $d{=}256$, 8 heads, 4.6M parameters) reads the public battle state as
17 tokens: 12 unit tokens covering both six-unit rosters (concatenating learned embeddings of species, item,
ability, nature, and moves with fixed base stats, public battle state, and usage-prior stat quantiles for opposing
units), 2 side tokens, 1 field token, and up to 2 Bo3 \emph{memory tokens} summarizing earlier games of the set
(winner, turn count, leads, brought/fainted/Mega units, and move counts). For the four active units, the simulator
computes exact one-step oracle features—expected, minimum, and maximum damage, KO probabilities, and turn-order
relations—which enter the field and move encodings. Actions for the two active slots are decoded autoregressively
via pointer attention, $p(a,b) = p(a)\,p(b\,|\,a)$, alongside target, Mega Evolution, team-preview (lead and bring),
and win-probability ($V\in[0,1]$) heads.

We train by behavior cloning on 235{,}995 human Bo3 games (2.66M decisions across three regulations, weighted by
player rating and doubled for the current regulation), masking Bo3 memory tokens with probability 0.3 so a single
network handles both game 1 and games 2--3. Each seed trains in 1.4 hours on one RTX 4080 Super.

\subsection{Robust one-turn matrix-game search}
\label{sec:search}
At each decision, the policy proposes the top-$k$ ($k{=}6$) joint actions for our side and—evaluated from the
opponent's view—for the opponent. Every pair $(i,j)$ is simulated for one turn across random seeds in a battle
rebuilt from the public state (our spreads exact; opponent spreads inferred as in \S\ref{sec:adapt}), blending
short greedy rollouts into $V$ during late endgames (exact seed and rollout settings in Appendix~A). Because the rebuilt battle holds only the four brought units per side, terminal cells resolve accurately;
cells halting at forced replacements are settled over replacement pairs via mini-matrix values, and our own faint
replacements are searched analogously. Averaging across seeds produces payoff matrix $P\in[0,1]^{k\times k}$.

We solve $P$ via 1{,}000 iterations of regret matching$^+$ (RM$^+$) with linear averaging \cite{rmplus}, yielding
equilibrium strategies $(x,y)$. Let $y'$ denote $y$ adjusted by the opponent record (\S\ref{sec:adapt}). Each row
$r$ is scored by
\begin{equation}
u_r = (1-c)\,(P y')_r + c \min_{j \in \mathcal{J}} P_{rj},
\label{eq:cover}
\end{equation}
where $c{=}0.5$ is the \emph{cover} weight and $\mathcal{J}$ is the set of \emph{plausible} opponent replies:
candidates whose policy prior is at least $0.2$ of the opponent's top action, plus any joint action observed from
this opponent in this position. A \emph{margin rule} keeps the cloned policy's top choice (row 0) unless another
row beats it by at least $m{=}0.05$: $r^* = \arg\max_r u_r$ if $\max_r u_r - u_0 > m$, else $0$. Team preview is
searched identically over the top-4 lead pairs per side (top-8 of ours when opponent leads are recorded), running
at a median 2--3\,s per turn on a laptop CPU. To curb one-turn horizon myopia, three lightweight diagnostic
penalties (boosting under KO threat, switching into a KO, and unthreatened Protect; exact formulas in Appendix~A)
are subtracted from $u_r$; they are neutral in general play (Section~\ref{sec:results}) and guard specific
high-risk matchups.

\paragraph{Connection to RNR and safe-exploitation bound.} Standard Restricted Nash Response \cite{rnr} maximizes
$p(x^\top P y_{\text{model}})+(1-p)\min_j(x^\top P)_j$ over mixed strategies $x$. Eq.~(\ref{eq:cover}) acts as a
plausibility-restricted, prior-anchored single-step analogue: limiting the worst case to $\mathcal{J}$ prevents
implausible tail columns in a truncated $k\times k$ game from dominating, while margin anchoring shields the human
prior from leaf-value noise. Formally, Eq.~(\ref{eq:cover}) bounds worst-case loss against any adversary:

\begin{proposition}[Plausibility-Restricted Safe Exploitation]
\label{prop:cover}
Let $P\in[0,1]^{k\times k}$ be the true payoff matrix, $\hat{P}$ an estimate with $\|\hat{P}-P\|_\infty\le\varepsilon$,
and $y^*$ any opponent reply placing at most $\delta$ probability mass outside $\mathcal{J}$. Let
$r_{\text{safe}}\in\arg\max_r\min_{j\in\mathcal{J}} P_{rj}$, and let $r^*$ be selected by Eq.~(\ref{eq:cover})
with cover weight $c\in(0,1]$ and margin $m\ge 0$ (no penalties). Then
\begin{equation}
(P y^*)_{r^*} \;\ge\; \min_{j\in\mathcal{J}} P_{r_{\text{safe}},j} \;-\; \frac{1-c}{c}\,G \;-\; \frac{m}{c} \;-\; 2\varepsilon \;-\; \delta,
\label{eq:bound}
\end{equation}
where $G = \max(0,\,(\hat{P}y')_{r^*} - (\hat{P}y')_{r_{\text{safe}}})\in[0,1]$ is the exploitation gain pursued
over $r_{\text{safe}}$.
\end{proposition}
\noindent Proof in Appendix~A (four lines from $\hat{u}_{r^*}\ge\hat{u}_{r_{\text{safe}}}-m$ and
$(Py^*)_r\ge(1-\delta)\min_{j\in\mathcal{J}}P_{rj}$). Eq.~(\ref{eq:bound}) makes explicit how worst-case safety
scales with the exploitation ratio $(1-c)/c$, prior anchoring $m/c$, value noise $2\varepsilon$, and top-$k$ tail
leakage $\delta$.

\subsection{Two-scale adaptation}
\label{sec:adapt}
\paragraph{Within-set memory and lead shifts.} Learned Bo3 memory tokens condition both the turn policy and preview
heads on earlier games of the current set. Following expert feedback (Section~\ref{sec:ladder}), v3/v4 also add a
$0.10$ penalty against repeating a lead pair that lost the previous game.

\paragraph{Three-layer back-off opponent record.} Across games of a set and across rematches, Xatu maintains an
$n$-gram-style hierarchical record of each opponent's actions: layer 1 indexes exact public positions per opponent
and team sheet; layer 2 abstracts positions and actions to species and move names so evidence transfers when an
opponent changes teams; layer 3 tracks scene-conditioned action-class habits (turn 1, mid-game, last unit) to
reweight candidate priors. Given layer distribution $q_\ell$ and observation count $n_\ell$,
\begin{equation}
y' = \lambda_1 q_1 + (1-\lambda_1)\big[\lambda_2 q_2 + (1-\lambda_2)[\lambda_3 q_3 + (1-\lambda_3)\,y]\big],
\label{eq:backoff}
\end{equation}
with $\lambda_\ell = \min(\bar\lambda_\ell, n_\ell/(n_\ell+1))$ and caps $\bar\lambda=(0.75,0.50,0.25)$. Any
previously observed action missing from the opponent's top-$k$ is appended to $P$ and $\mathcal{J}$. Unseen
opponents leave $y$ untouched, and cover protects against sudden behavioral shifts.

\paragraph{Hidden-stat inference, mixing, and team choice.} Equal-priority turn order, pre-action KOs, and observed
damage rolls filter the top-24 usage-statistics spreads per species and nature into a persistent posterior carried
across games and rematches against the same opponent and team. To prevent recurring opponents from exploiting
deterministic choices, Xatu samples among rows within the mixing margin of $\max_r u_r$ weighted by our RM$^+$
equilibrium mixture $x$ (against seen opponents within $0.05$ in v2; against all opponents from game 1 within
$0.02$ in v3/v4). Finally, because regular ladder bots adapt their teams to counter a static roster, our
exploratory v4 run selects each set's team from a five-team pool via discounted Thompson sampling (decay 0.98/set,
draw probabilities clamped to $[0.06, 0.40]$, seeded at quarter weight from prior runs).

\section{Experimental Setup}
\label{sec:setup}
\paragraph{Data, splits, and naming.} We scraped 946{,}850 public replays (238{,}740 Bo3) across three regulations
and hashed by Bo3 set into train, validation, test, and \emph{test\_future} (the final week before BC-Base's
freeze, measuring temporal shift; exact sizes in Appendix~A), plus a \emph{post-cutoff} split of 12{,}420 unseen
M-C Bo3 games uploaded after BC-Main was frozen. Our own bot accounts are
excluded, and closed-sheet (Bo1) games are tested only as a training ablation (+Bo1). Throughout, BC-Base, BC-Main,
and BC-Latest denote policy checkpoints; S0--S10 denote incremental ablation steps (Table~\ref{tab:league});
v1--v4 denote frozen ladder configurations: v1 = S9, v2 = S10 (adding exact terminal cells, replacement settling,
switch search, posterior spreads, and $x$-mixing), v3 adds game-1 mixing and lost-lead penalty, and v4 adds
BC-Latest plus Thompson-sampling team choice (Table~\ref{tab:ladder}). Our three core teams are referred to by
archetype as Sand, Balanced, and Rain.

\paragraph{Simulator opponents, compute, and decision rules.} Simulator Bo3 sets run in Showdown's exact engine
with hidden opponent spreads drawn from usage statistics. Opponents comprise \emph{bc} (BC-Base without search, 400
test teams), \emph{lad} (fixed-search BC-Base on ladder opponents' teams), scripted baselines (\emph{heur.},
\emph{greedy}, poke-env's \emph{SH} \cite{vgcbench}, and Mega-enabled \emph{SH+M}), \emph{meta}
(fixed-search BC-Base on the empirical ladder sheet pool), two bot emulators (\emph{P}, \emph{H}) fine-tuned on two
adaptive ladder bots' decisions (held-out NLL $0.982\to 0.922$) with fixed search on their own team pools
(calibrated on early BC-Base at 46\%/56\% vs.\ 36--40\%/55--58\% live), and \emph{learn}, a searching opponent that
keeps its own three-layer record of our play across 10-set series. Training took 1.4 hours per model
on one RTX 4080 Super ($\approx 11$ GPU-hours for final checkpoints; $\approx 100$ GPU-hours for the entire project
including failed self-play runs—roughly $1/190$ of prior Bo3 self-play compute \cite{pokaitrainer}); all search,
simulator leagues, and ladder runs ran on one Apple M4 Pro laptop CPU. Every change followed a pre-written
acceptance rule (two disclosed exceptions: back-off layers 2--3 at $+1.5$\pp\ vs.\ the $+2$\pp\ bar as consistently
non-negative, and two search fixes adopted after a second pre-registered confirmation, Appendix~E).

\section{Results}
\label{sec:results}
\begin{table}[t]
\centering\footnotesize
\setlength{\tabcolsep}{2.5pt}
\resizebox{\columnwidth}{!}{%
\begin{tabular}{lcccc}
\toprule
Choice NLL $\downarrow$ & BC-Base & BC-Main & BC-Main+Bo1 & BC-Latest$^*$ \\
\midrule
test, all regulations & 1.0505 & 1.0499 & 1.0515 & 1.0481 \\
test, M-C & 1.0427 & \textbf{1.0398} & 1.0440 & 1.0367 \\
test\_future (M-C) & 1.0436 & \textbf{1.0310} & 1.0343 & 1.0263 \\
post-cutoff (M-C, unseen) & 1.0667 & \textbf{1.0522} & 1.0548 & --- \\
\midrule
\multicolumn{5}{l}{\emph{Post-cutoff Games 2--3: Bo3 memory shown vs.\ hidden}} \\
\quad lead-pair exact $\uparrow$ & .389 / .190 & \textbf{.403} / .199 & --- & --- \\
\quad bring-four exact $\uparrow$ & .477 / .214 & \textbf{.491} / .241 & --- & --- \\
\quad lead NLL $\downarrow$ & 3.15 / 3.59 & \textbf{3.13} / 3.55 & --- & --- \\
\quad turn choice NLL $\downarrow$ & 1.060 / 1.083 & \textbf{1.046} / 1.067 & --- & --- \\
\midrule
sim.\ acceptance, mean & .644 & \textbf{.663} & .654 & --- \\
\bottomrule
\end{tabular}%
}
\caption{Cloned policies (3-seed mean, std 0.002--0.005). Post-cutoff: 12{,}420 unseen M-C Bo3 games. Middle:
same checkpoint with Bo3 memory shown vs.\ masked. +Bo1: adds 678k closed-sheet games. $^*$BC-Latest: 1 seed with 20k
newer games (post-cutoff included).}
\label{tab:bc}
\end{table}

\paragraph{Cloned policy and within-set memory.} Newer Bo3 data improves both \emph{test\_future} and completely
unseen \emph{post-cutoff} NLL (1.052 vs.\ 1.067, every BC-Main seed below BC-Base; top-1 accuracy 58.6\% vs.\ 58.0\%;
Table~\ref{tab:bc}), while adding 678k closed-sheet (+Bo1) games hurts every M-C split. Inside the full agent, BC-Main gains $+10.0$\pp\ against Bot-P and $+1.7$\pp\ against lad (trailing BC-Base only against plain BC-Base, which BC-Base
models with identical weights). Crucially, evaluating the exact same BC-Main checkpoint on the 12{,}420 unseen
post-cutoff games with Bo3 memory tokens shown versus masked doubles game-2/3 lead-pair exact match from 19.9\% to
40.3\% and bring-four match from 24.1\% to 49.1\%, lowering lead NLL by 0.42 nats and turn choice NLL from 1.067 to
1.046.

\begin{table}[t]
\centering\footnotesize
\setlength{\tabcolsep}{2pt}
\resizebox{\columnwidth}{!}{%
\begin{tabular}{lccc|cc|c}
\toprule
 & \multicolumn{5}{c|}{final policy (BC-Main)} & BC-Base \\
Step & bc & lad & mean & heur. & greedy & mean \\
\midrule
S0 cloned policy & .668 & .333 & .501 & .993 & .907 & .432 \\
S1 + turn search & .778 & .472 & .625 & .987 & .910 & .605 \\
S2 + preview search & .762 & .522 & .642 & .983 & .907 & .659 \\
S3 + history & .803 & .564 & .684 & .983 & .907 & .657 \\
S4 + cover, $k{=}6$ & .832 & .614 & .723 & .987 & .913 & .765 \\
S5 + setup risk & .815 & .636 & .726 & .980 & .923 & .759 \\
S6 + switch, Protect rules & .830 & .633 & .732 & .987 & .920 & .749 \\
S7 + stat-point inference & .812 & .647 & .730 & .990 & .920 & .766 \\
S8 + endgame rollouts & .827 & .647 & .737 & .997 & .940 & .767 \\
S9 + record layers 2--3 & .845 & .658 & .752 & .983 & .943 & --- \\
S10 + settle, switch, mix & \textbf{.892} & \textbf{.669} & \textbf{.781} & .993 & .933 & --- \\
\midrule
\multicolumn{7}{l}{\emph{Leave-one-out ablation from S7 (pp change; without rollouts)}} \\
\quad $-$ preview search & $+2.3$ & $-6.4$ & $-2.1$ & & & $-1.3$ \\
\quad $-$ history & $-0.9$ & $-1.1$ & $-1.0$ & & & $-0.2$ \\
\quad $-$ \textbf{cover} & $-1.9$ & $\mathbf{-9.4}$ & $\mathbf{-5.7}$ & & & $\mathbf{-9.4}$ \\
\quad $-$ three penalties (S5--S6) & $+1.6$ & $+0.6$ & $+1.1$ & & & $+0.0$ \\
\quad $-$ stat inference & $+1.8$ & $-1.4$ & $+0.2$ & & & $-1.7$ \\
\bottomrule
\end{tabular}%
}
\caption{Incremental league on Sand (3 seeds pooled: 600 sets vs.\ bc/heur./greedy, 360 vs.\ lad). S10 (v2) adds
exact terminals, replacement settling, switch search, posterior spreads, and $x$-mixing. Mean averages bc and lad.
Bottom: leave-one-out ablation from S7 (SE $\approx 2$\pp, lad $\approx 3.5$\pp); full-system multi-team ablations
appear in Table~\ref{tab:baselines}.}
\label{tab:league}
\end{table}

\paragraph{Incremental league and component ablations.} From S0 to S10 on Sand (Table~\ref{tab:league}), Xatu gains
$+22.4$\pp\ against bc and $+33.6$\pp\ against lad, led by one-turn search ($+11.0$ and $+13.9$\pp). In S7
leave-one-out, cover is by far the largest single component ($-9.4$\pp\ vs.\ lad; $-10.3$\pp\ with BC-Base),
altering the top action in 28--30\% of ladder and expert turns; preview search is second ($-6.4$\pp). The three
horizon-myopia penalties are neutral overall ($+1.1$\pp\ when removed) while lifting win rate from 21\% to 39\% on
a targeted setup matchup. Against poke-env's SH, Xatu wins 95.4\% of games and 99\% of sets (94.4\% vs.\ SH+M;
VGC-Bench reports 80--83\% on Reg I \cite{vgcbench}). Isolated series tests verify each adaptation mechanism: exact
layer-1 tracking adds $+1.7$\pp\ against repeating opponents; back-off layers 2--3 add $+1.5$\pp\ across 8-set
team-switching series whereas dropping layer 2 turns negative ($-0.7$\pp); $x$-weighted mixing gains $+3.2$\pp\
against learn whereas uniform mixing loses $-2.8$\pp; inferred Speed bounds contain the true value in 167 of 170
checks (98.2\%); and exact terminal/settle/switch fixes add $+2.0$--$2.2$\pp\ (Appendix~E).

\begin{table}[t]
\centering\footnotesize
\setlength{\tabcolsep}{2.5pt}
\resizebox{\columnwidth}{!}{%
\begin{tabular}{lcccc}
\toprule
\multicolumn{5}{l}{\textbf{(a) Pok\'emon VGC} (5{,}040 Bo3 sets across Sand, Balanced, Rain)} \\
Method (840 sets/arm) & lad & P & learn & mean ($\Delta$) \\
\midrule
\textbf{Xatu v3} (RM$^+$+Cover+Adapt) & \textbf{.808} & .733 & .713 & .752 (---) \\
No-RM$^+$ (Prior+Cover+Adapt) & .787 & .730 & \textbf{.760} & \textbf{.759} ($+0.7$) \\
RNR ($p{=}0.5$) & .792 & \textbf{.740} & .673 & .735 ($-1.7$) \\
No-Cover ($c{=}0$) & .742 & .690 & .683 & .705 ($-4.7$) \\
No-Adaptation (all off) & .750 & .617 & .617 & .661 ($\mathbf{-9.1}$) \\
Pure Nash ($x$ from RM$^+$) & .696 & .657 & .610 & .654 ($\mathbf{-9.8}$) \\
\midrule
\multicolumn{5}{l}{\textbf{(b) Noisy Zero-Sum Matrix Games} (15{,}000 turns, $k{=}6$, $\sigma{=}0.10$)} \\
Method (1{,}500 games $\times$ 10 turns) & True-Nash & Plaus.-BR & Prior-Shift & mean \\
\midrule
\textbf{Full} (RM$^+$+Cover+Margin) & .465 & \textbf{.430} & .552 & .482 \\
No-RM$^+$ (Prior+Cover+Margin) & \textbf{.466} & .429 & \textbf{.560} & \textbf{.485} \\
No-Cover ($c{=}0$) & .462 & .427 & .550 & .480 \\
RNR ($p{=}0.5$) & .462 & .401 & .532 & .465 \\
Pure Nash ($x$ from RM$^+$) & .457 & .386 & .506 & .450 \\
\bottomrule
\end{tabular}%
}
\caption{\textbf{(a)} Multi-team comparison on VGC (SE 2.5--3.0\pp; 240 lad, 300 P, 300 learn sets/arm; rollouts
off; RNR per \protect\cite{rnr}); Xatu v3 and No-RM$^+$ tie within 1 SE overall, with RM$^+$ leading vs.\ searching
lad and prior leading vs.\ biased learn. \textbf{(b)} Domain-independent noisy zero-sum matrix games
(SE 0.11--0.16\pp), reproducing the exact algorithm ranking outside Pok\'emon.}
\label{tab:baselines}
\end{table}

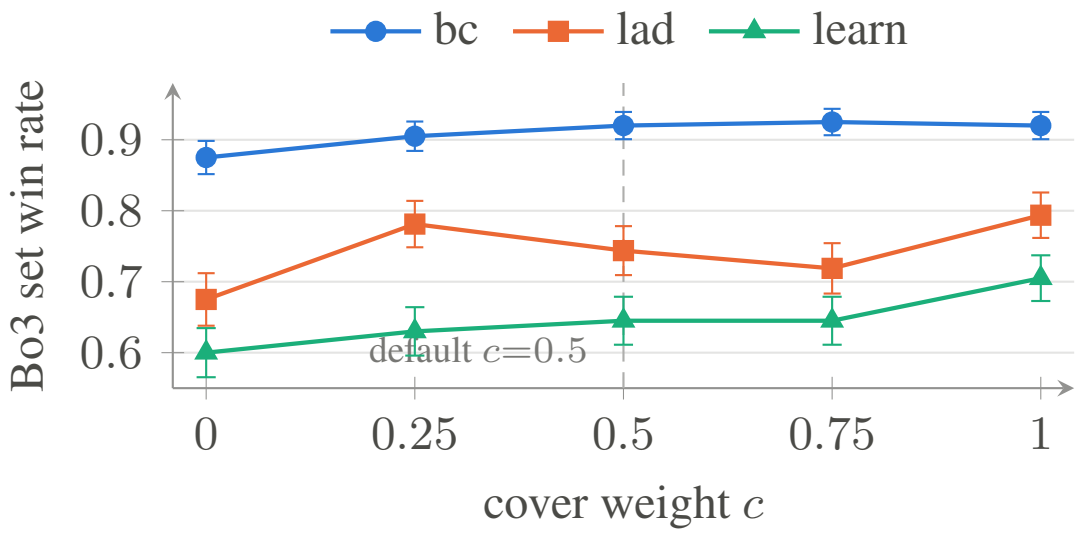
\begin{figure}[t]
\centering
\begin{tikzpicture}
\pgfplotsset{table/col sep=comma}
\begin{axis}[
  width=0.88\columnwidth, height=3.6cm,
  xlabel={cover weight $c$}, ylabel={Bo3 set win rate},
  xmin=-0.04, xmax=1.04, ymin=0.55, ymax=0.98,
  xtick={0.0,0.25,0.5,0.75,1.0}, ytick={0.60,0.70,0.80,0.90},
  axis lines=left, axis line style={ink!60}, tick style={ink!60},
  ymajorgrids, grid style={ink!15}, unbounded coords=discard, filter discard warning=false, clip=false,
  label style={font=\footnotesize, text=ink}, tick label style={font=\footnotesize, text=ink},
  legend style={font=\footnotesize, draw=none, fill=none, text=ink, at={(0.5,1.03)}, anchor=south, legend columns=4,
                /tikz/every even column/.append style={column sep=4pt}},
  legend cell align=left]
\draw[ink!45, densely dashed] (axis cs:0.5,0.55) -- (axis cs:0.5,0.98);
\node[font=\scriptsize, text=ink!75, anchor=south east] at (axis cs:0.48,0.56) {default $c{=}0.5$};
\addplot[cA, thick, mark=*, mark size=1.6pt, error bars/.cd, y dir=both, y explicit]
  table[x=c, y=bc, y error=bc_se] {figures/cover_sweep.csv};
\addlegendentry{bc}
\addplot[cB, thick, mark=square*, mark size=1.6pt, error bars/.cd, y dir=both, y explicit]
  table[x=c, y=lad, y error=lad_se] {figures/cover_sweep.csv};
\addlegendentry{lad}
\addplot[cC, thick, mark=triangle*, mark size=1.8pt, error bars/.cd, y dir=both, y explicit]
  table[x=c, y=learn, y error=learn_se] {figures/cover_sweep.csv};
\addlegendentry{learn}
\end{axis}
\end{tikzpicture}
\caption{Sensitivity to cover weight $c\in[0,1]$ in v3 (Sand + Balanced; 200 bc, 160 lad, 200 learn sets/point;
$\pm 1$\,SE). Any $c\ge 0.25$ sharply outperforms $c{=}0$, with a broad plateau through $c{=}1.0$.}
\label{fig:cover}
\end{figure}

\paragraph{Game-theoretic baselines and bundled adaptation.} Table~\ref{tab:baselines}(a) compares six controlled
arms across all three core teams (5{,}040 sets; per-team breakdown in Appendix~E). On the exact same $k\times k$
payoff matrices, Xatu v3 outperforms Pure Nash sampling by $+9.8$\pp, Restricted Nash Response ($p{=}0.5$) by
$+1.7$\pp\ ($+4.0$\pp\ against learn), and removing cover by $+4.7$\pp\ ($+6.6$\pp\ vs.\ lad). Under noisy leaf
evaluations, unconstrained equilibrium sampling spreads mass onto spuriously overestimated rows, whereas cover plus
prior anchoring suppresses this optimizer's curse. Meanwhile, although individual adaptation pieces sit near
sampling noise in single-set S7 LOO, disabling \emph{all} two-scale adaptation jointly drops multi-team win rate by
$-9.1$\pp—including $-11.6$\pp\ against Bot-P and $-9.6$\pp\ against learn—holding on every team. Replacing the
RM$^+$ reply $y$ with the policy prior (No-RM$^+$) loses $-2.1$\pp\ against searching lad yet gains $+4.7$\pp\
against prior-biased learn, indicating that cover carries the main robustness burden while equilibrium versus prior
expectations trade off against equilibrium-like versus biased opponents.

\paragraph{Cover sensitivity and generalization outside Pok\'emon.} Sweeping $c\in[0,1]$ across Sand and Balanced
(Figure~\ref{fig:cover}) shows a sharp jump once cover is enabled, from mean 0.717 at $c{=}0$ to 0.772 at
$c{=}0.25$, followed by a broad plateau extending through $c{=}1.0$ (mean 0.806). Notably, even pure
plausibility-restricted maximin ($c{=}1.0$) stays strong—avoiding passive collapse because the minimum is
restricted to $\mathcal{J}$ and anchored to row 0. Even at $c{=}1.0$, opponent adaptation still operates through
team-preview lead prediction, Bo3 memory tokens, hidden-stat posteriors, equilibrium mixing, and adding observed
replies to $\mathcal{J}$. We kept the pre-registered $c{=}0.5$ (rather than retuning post hoc) so the agent sits
safely on the plateau while also weighting $y'$ directly in turn expectations. To verify that these gains are not specific to Pok\'emon, Table~\ref{tab:baselines}(b) evaluates the same five decision rules on a domain-independent
sequential-state noisy zero-sum matrix-game benchmark (15{,}000 turns; Appendix~E). It reproduces the exact same
ranking (Full/No-RM$^+$ $>$ No-Cover $>$ RNR $>$ Pure Nash), with Full leading RNR by $+1.8$\pp\ and Pure Nash by
$+3.3$\pp.

\paragraph{Negative results.} Self-play PPO from BC-Base did not improve over BC-Base (51.5\% win rate), expert
iteration trailed search by 8.4\pp\ (68.3\% vs.\ 76.7\%), and two-turn endgame search added $+0.1$\pp\ over
2{,}000 games; all 20 dropped changes appear in Appendix~G.

\section{Deployment: Public Ladder and Expert Matches}
\label{sec:ladder}
\begin{table}[t]
\centering\footnotesize
\setlength{\tabcolsep}{1.6pt}
\resizebox{\columnwidth}{!}{%
\begin{tabular}{rlcccccc}
\toprule
sets & run & W-L & win rate [95\%] & perf. & Elo & Glicko & GXE \\
\midrule
75 & v1 & 53-22 & .707 [.60, .80] & --- & 1405 & 1705 & 74.7 \\
 & v2 & 54-21 & .720 [.61, .81] & 1420 & 1423 & 1689 & 73.1 \\
 & v3 & 53-22 & .707 [.60, .80] & 1436 & 1537 & 1687 & 72.9 \\
 & v4 & 57-18 & .760 [.65, .84] & 1462 & 1466 & 1681 & 72.2 \\
100 & v1 & 65-35 & .650 [.55, .74] & --- & 1338 & 1681 & 72.3 \\
 & v2 & 69-31 & .690 [.59, .77] & 1415 & 1377 & 1683 & 72.5 \\
 & v3 & 69-31 & .690 [.59, .77] & 1435 & 1456 & 1691 & 73.3 \\
 & v4 & 76-24 & .760 [.67, .83] & 1482 & 1478 & 1688 & 73.0 \\
150 & v1 & 89-61 & .593 [.51, .67] & --- & 1299 & 1647 & 68.5 \\
 & v2 & 98-52 & .653 [.57, .73] & 1417 & 1471 & 1663 & 70.4 \\
 & v3 & 102-48 & .680 [.60, .75] & 1422 & 1401 & 1677 & 71.8 \\
 & v4 & 114-36 & .760 [.69, .82] & 1509 & 1533 & 1695 & 73.7 \\
225 & v2 & 144-81 & .640 [.58, .70] & 1427 & 1534 & 1670 & 71.2 \\
 & v3 & 150-75 & .667 [.60, .73] & 1447 & \textbf{1555} & 1684 & 72.7 \\
 & v4 & \textbf{170-55} & \textbf{.756 [.70, .81]} & \textbf{1530} & 1511 & \textbf{1701} & \textbf{74.4} \\
\multicolumn{8}{l}{peak Elo (after set): v2 1534 (225), v3 1555 (225), \textbf{v4 1612 (163)}} \\
\multicolumn{8}{l}{v4 at set 163: Glicko 1707, GXE 75.0\%} \\
\midrule
75 & prior$^\dagger$ & 44-31 & .587 & --- & 1350--1400 & --- & 72--74 \\
 & prior$^\dagger$ & 45-30 & .600 & --- & 1350--1400 & --- & 72--74 \\
\bottomrule
\end{tabular}%
}
\caption{Pre-registered ladder runs on fresh accounts (Wilson 95\% CI; Glicko RD 25--42; bold = best 225-set
endpoint). Perf.: Elo predicting sets won. Peak Elo is descriptive. $^\dagger$Prior work \protect\cite{pokaitrainer}
on previous reg.\ M-B, pre-bot-separation.}
\label{tab:ladder}
\end{table}

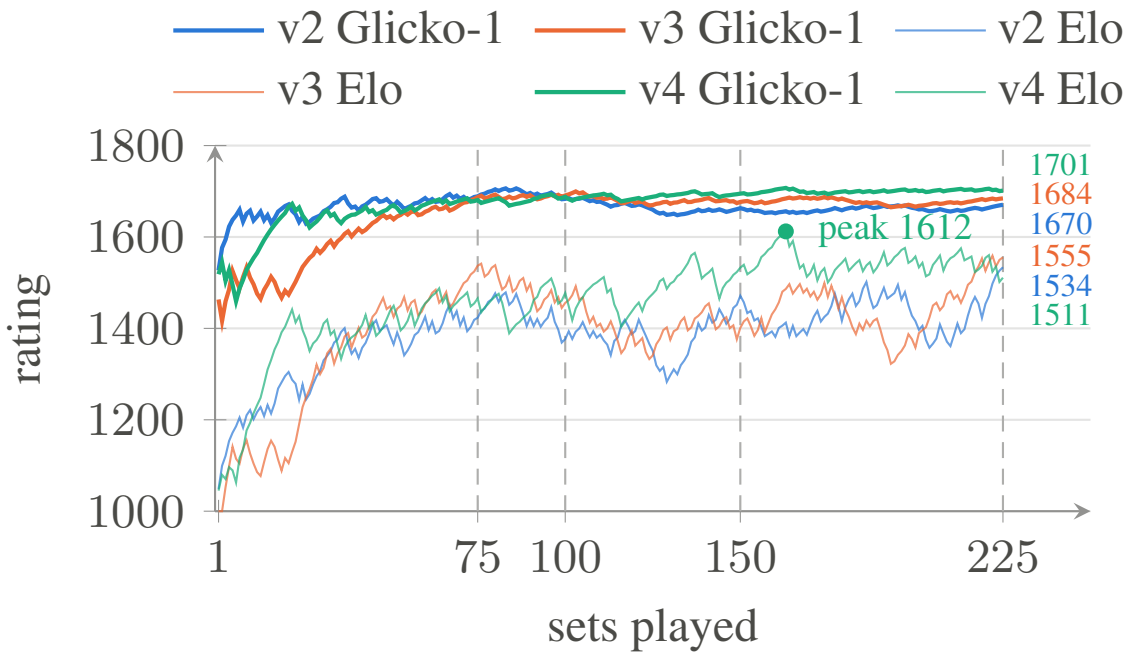
\begin{figure}[t]
\centering
\begin{tikzpicture}
\pgfplotsset{table/col sep=comma}
\begin{axis}[
  width=0.86\columnwidth, height=4.0cm,
  xlabel={sets played}, ylabel={rating},
  xmin=0, xmax=250, ymin=1000, ymax=1800,
  xtick={1,75,100,150,225}, ytick={1000,1200,1400,1600,1800}, yticklabel style={/pgf/number format/1000 sep=},
  axis lines=left, axis line style={ink!60}, tick style={ink!60},
  ymajorgrids, grid style={ink!15}, unbounded coords=jump, clip=false,
  label style={font=\footnotesize, text=ink}, tick label style={font=\footnotesize, text=ink},
  legend style={font=\footnotesize, draw=none, fill=none, text=ink, at={(0.5,1.03)}, anchor=south, legend columns=3,
                /tikz/every even column/.append style={column sep=3pt}},
  legend cell align=left]
\foreach \c in {75,100,150,225} {\edef\tmp{\noexpand\draw[ink!45, densely dashed] (axis cs:\c,1000) -- (axis cs:\c,1800);}\tmp}
\addplot[cA, thick, no marks] table[x=set, y=glicko] {figures/final3-curve.csv};
\addlegendentry{v2 Glicko-1}
\addplot[cB, thick, no marks] table[x=set, y=glicko] {figures/final4-curve.csv};
\addlegendentry{v3 Glicko-1}
\addplot[cA, thin, no marks, opacity=0.7] table[x=set, y=elo] {figures/final3-curve.csv};
\addlegendentry{v2 Elo}
\addplot[cB, thin, no marks, opacity=0.7] table[x=set, y=elo] {figures/final4-curve.csv};
\addlegendentry{v3 Elo}
\IfFileExists{figures/final5-curve.csv}{
\addplot[cC, thick, no marks] table[x=set, y=glicko] {figures/final5-curve.csv};
\addlegendentry{v4 Glicko-1}
\addplot[cC, thin, no marks, opacity=0.7] table[x=set, y=elo] {figures/final5-curve.csv};
\addlegendentry{v4 Elo}
\node[font=\tiny, text=cC, anchor=west] at (axis cs:227,1760) {1701};
\node[font=\tiny, text=cC, anchor=west] at (axis cs:227,1430) {1511};
\addplot[cC, only marks, mark=*, mark size=1.3pt, forget plot] coordinates {(163,1612.2)};
\node[font=\scriptsize, text=cC, anchor=west] at (axis cs:167,1615) {peak 1612};
}{}
\node[font=\tiny, text=cB, anchor=west] at (axis cs:227,1695) {1684};
\node[font=\tiny, text=cA, anchor=west] at (axis cs:227,1630) {1670};
\node[font=\tiny, text=cB, anchor=west] at (axis cs:227,1560) {1555};
\node[font=\tiny, text=cA, anchor=west] at (axis cs:227,1495) {1534};
\end{axis}
\end{tikzpicture}
\caption{Server ratings over the 225-set runs (v2: 144--81; v3: 150--75; v4: 170--55). Dashed: pre-registered
checkpoints. Glicko-1 (GXE 70--75\% after set 75) stabilizes faster than Elo.}
\label{fig:ladder}
\end{figure}

\begin{figure}[t]
\centering
\includegraphics[width=0.72\columnwidth]{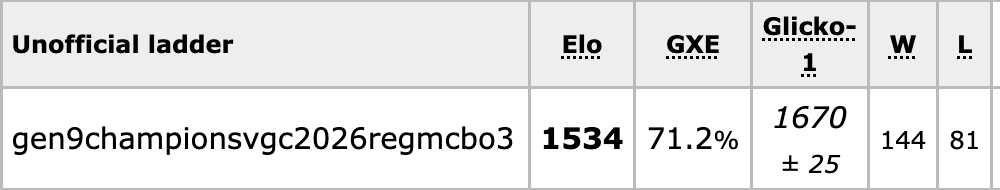}\\[0.4mm]
\includegraphics[width=0.72\columnwidth]{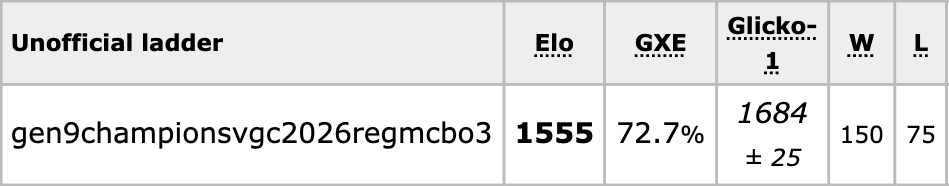}\\[0.4mm]
\includegraphics[width=0.72\columnwidth]{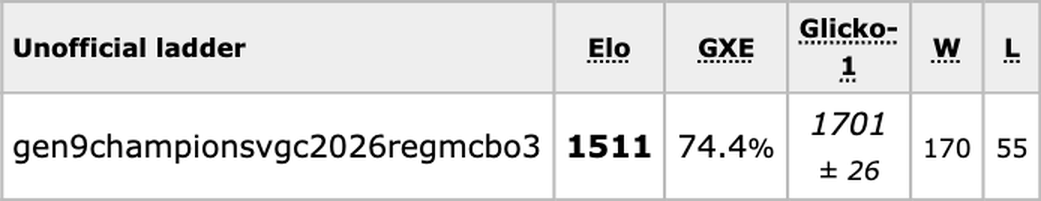}\\[0.8mm]
{\footnotesize (a) Server account rows after the three 225-set runs (v2, v3, v4 top to bottom): Elo 1534/1555/1511,
GXE 71.2/72.7/74.4\%, Glicko-1 1670/1684/1701.}\\[1.5mm]
\includegraphics[width=0.56\columnwidth]{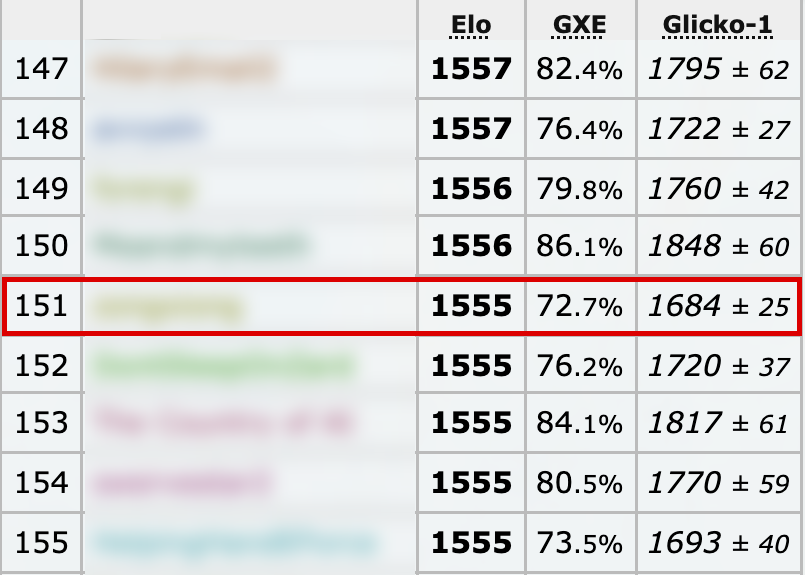}\\[0.8mm]
{\footnotesize (b) Public M-C Bo3 ladder with bots shown after v3 (rank 151; v2 rank 231 in Appendix~F; v4 peaked at
Elo 1612 after set 163).}
\caption{Server evidence at the pre-registered 225-set endpoints (names blurred for review).}
\label{fig:screenshot}
\end{figure}

\paragraph{Pre-registered ladder runs.} After bot separation, human share fell from 31\% to 9\%, turning the bot
ladder into an adaptive recurring league (during development, one frequent bot changed teams across five days to
push our win rate from 51\% to 21\%, though we won 69\% when it mirrored our team). Every evaluation ran frozen for
a pre-registered length on a fresh registered account with an empty book (Table~\ref{tab:ladder},
Figure~\ref{fig:ladder}; official screenshots in Figure~\ref{fig:screenshot} and Appendix~F). After an initial
150-set v1 run (59.3\%), three 225-set runs achieved:
\begin{itemize}
\item \textbf{v2} (frozen system played by human experts): won 64.0\% of sets, finishing at endpoint Elo 1534 (rank
231 with bots shown) and Glicko-1 $1670\pm25$.
\item \textbf{v3} (adds game-1 mixing within 0.02 and lost-lead penalty): won 66.7\% of sets, finishing at endpoint
Elo 1555—rank 151 with bots shown, placing in the top 1.0\% of at least 14{,}694 accounts observed in public format
replays. Its $+2.7$\pp\ edge over v2 mirrors its $+2.0$\pp\ simulator gain (Appendix~E).
\item \textbf{v4} (exploratory run adding BC-Latest—trained on 20k newer games, $+2.9$\pp\ in simulator
acceptance—and five-team Thompson sampling, played over 24 hours): won 75.6\% of sets, reaching performance Elo
1530 and Glicko-1 $1701\pm26$; Elo peaked at 1612 after set 163 and settled at 1511 at set 225.
\end{itemize}
At 75 sets, our runs stood at 70.7--76.0\% versus PokaiTrainer's 58.7--60.0\% on the previous regulation M-B
($190\times$ training compute; a direct match was impossible as PokaiTrainer is unreleased and built for M-B).

\paragraph{Recurring bots, comebacks, and team selection.} Across v3 (82\% rematches; 171 of 225 sets vs.\ 7 bots)
and v4 (87\% rematches), Xatu held steady even as recurring bots paused and returned with improved play on the same
team (Appendix~C). In v2 (Appendix~D), Xatu beat Elo expectations against both opted-in humans ($+6.3$\pp) and bots
($+3.5$\pp), and against $\ge 1500$-rated foes by $+25$\pp. In v4 (Appendix~D), win rate stayed flat across all
five 45-set blocks, reached 81.2\% against repeat opponents keeping their team, and Thompson sampling directed 58\%
of draws to the two highest-performing teams (Sand 81.0\%, fresh2 77.9\%); a 2{,}000-trial offline counterfactual
replay isolates a $+1.1$\pp\ bandit gain over uniform draw ($+0.7$\pp\ under a $-15$\pp\ mid-run counter). Across
versions, within-set recovery after losing game 1 rose monotonically: game-2 recovery climbed from 49.4\% to 51.9\%
to 59.4\%, and full-set comebacks from 25.3\% to 38.0\% to 40.6\% (Appendix~D).

\begin{table}[t]
\centering\footnotesize
\setlength{\tabcolsep}{2.2pt}
\resizebox{\columnwidth}{!}{%
\begin{tabular}{lclcc}
\toprule
player & tier & best results & sets & games \\
\midrule
E2 & I & Worlds top 8; Regional 2nd; PS 1700+ & 2-1 & 5-3 \\
E4 & I & Worlds top 32; Regional top 4 & 2-1 & 4-3 \\
E5 & I & Regional champion & 2-1 & 4-2 \\
E1 & II & VR 2026 top 8; PS 1500 & 2-1 & 4-3 \\
E3 & II & VR 2026 top 32 & 2-1 & 4-2 \\
E6 & II & VR 2026 top 32 & 2-1 & 5-2 \\
\midrule
all & & & 12-6 & 26-15 \\
\bottomrule
\end{tabular}%
}
\caption{Expert mirror matches vs.\ frozen v2 (3 Bo3 sets/player across Sand, Balanced, Rain in fixed order, sent
in advance, no calculators). Pooled sets: 12/18 (95\% Wilson CI 0.44--0.84); games: 26/41; per-player sweep: 6/6
($p{=}0.016$). Tiers: I, Worlds top 32 or Regional title; II, Victory Road top 32; all Champion tier (top 300). One
closed-sheet format-error set (0--2) excluded and replayed.}
\label{tab:experts}
\end{table}

\paragraph{Expert mirror matches.} To evaluate play against top humans outside the bot-heavy ladder, six invited
tournament experts—three Tier-I world-level players (Worlds top 8, Worlds top 32, Regional champion) and three
Tier-II Victory Road top-32 finishers, all in the official top-300 Champion tier—played three open-sheet Bo3 mirror
sets each against frozen v2 (Table~\ref{tab:experts}). Teams (Sand, Balanced, Rain) were sent in advance and played
in fixed order under tournament rules (timer on, no external calculators, fixed fee plus 25\% win bonus). Xatu won
12 of 18 sets (26--15 in games) and swept all six three-set series 2--1. By archetype, it went 6--0 with Rain, 4--2
with Sand, and 2--4 with Balanced, likely reflecting both Xatu's precision in fast damage-race mirrors and varying
human familiarity across archetypes. Experts praised v2's fundamentals and macro plans while noting predictable
game-1 leads (motivating v3's game-1 mixing) and missed low-prior defensive switches outside top-$k$.

\section{Conclusion}
A 4.6M-parameter policy cloned in 1.4 GPU-hours, paired with plausibility-restricted robust one-turn search
(\emph{cover}) and lightweight two-scale adaptation, runs on a laptop CPU, reaches the top 1\% of ranked accounts
(winning up to 75.6\% of sets in pre-registered 225-set runs), and sweeps all six three-set mirror series
2--1 against invited experts up to Worlds top 8. Ablations and a domain-independent matrix-game benchmark reveal a clear division of labor: cover plus
prior anchoring provides single-turn robustness under value noise (beating Pure Nash and RNR), while two-scale
adaptation doubles unseen opening prediction and delivers substantial gains against recurring and learning
opponents. Initializing self-play with set-level memory and scaling to deeper belief-state search are natural next
steps.

\section{Limitations}
\emph{Model-family bias}: simulator opponents share our BC architecture, so live ladder runs and expert matches
carry our primary strength claims. \emph{Shallow search and compute}: search is limited to one turn—extending to a
second turn under our branching truncation yielded no performance gain ($+0.1$\pp\ in endgames and lower win rate
full-game)—and naive self-play PPO did not improve over BC at our 100-GPU-hour project budget; deeper belief-state
search and larger self-play budgets \cite{pokaitrainer,mikumiku} likely unlock a higher ceiling. \emph{Evaluation
caveats}: post-separation ladder ratings reflect a bot-heavy pool; our RNR baseline uses a single trade-off
parameter ($p{=}0.5$) without sweeping $p$; v4 updated data and team selection jointly live (offline
counterfactuals isolate $+1.1$\pp\ from the bandit); and the expert study covers 18 mirror sets across three teams.

\section*{Ethical Statement}
\emph{Ladder.} Xatu ran solely on registered bot accounts (never concurrently); only opted-in humans matched it,
with their ratings unaffected. \emph{Data.} Training used public replays; account names served only for leak-free
splitting and excluding our own accounts, and released logs are anonymized. \emph{Expert study.} Six adult players
gave informed consent, could withdraw at any time, and received US\$17--21 (base fee plus 25\% win bonus) for a
30-minute session; no personal data beyond competitive tier was collected.

\bibliographystyle{named}
\bibliography{references}

\clearpage
\appendix

\section{Method Details, Algorithm, and Data Splits}
\label{app:method}

\paragraph{Network architecture and training.}
At each decision point, the policy--value network reads the public state from one player's perspective as 17 tokens
of width $d{=}256$: 12 unit tokens (one per Pok\'emon across both six-unit sheets), 2 side tokens (screens,
Tailwind, remaining units), 1 field token (weather, terrain, rooms, decision phase, Bo3 score), and up to 2 Bo3
memory tokens summarizing earlier games of the current set (winner, turn count, leads, brought/fainted/Mega units,
and per-move usage counts). Each unit token concatenates learned embeddings of species, item, ability, nature, and
four moves with fixed Dex statistics, public battle state (HP, status, stat stages, volatile conditions, PP, choice
lock), and—for opposing units—quantiles of hidden stats under a usage-statistics prior, projected to $d$ via an MLP.
Exact simulator-computed oracle features for the four active units (expected, minimum, and maximum damage rolls
including critical-hit chances, KO probability at current HP, immunity/hit indicator, and Trick-Room-aware move
order) are concatenated into the field token and move encodings.

A 4-layer pre-norm Transformer encoder (8 heads, FFN width $4d$, GELU) produces contextualized representations $h_f$
and $h_1,\dots,h_{12}$. Active-slot actions are scored by pointer attention,
$v^\top \mathrm{GELU}(W_q q_s + W_k k_c)$, decoded autoregressively as $p(a,b)=p(a)\,p(b\mid a)$ (conditioning slot
2 on slot 1's choice embedding and masking duplicate switches). Separate heads predict move targets (pointer over
two foes and the ally), Mega Evolution, team preview (per-unit lead and bring logits), and win probability
$V=\sigma(\mathrm{MLP}(h_f))$. Total size is 4.6M parameters.

Training minimizes $\mathcal{L} = \mathcal{L}_{\text{choice}} + 0.5\,\mathcal{L}_{\text{target}} +
0.2\,\mathcal{L}_{\text{mega}} + \mathcal{L}_{\text{preview}} + 0.5\,\mathcal{L}_{\text{value}}$ (cross-entropy
for choice/target; binary cross-entropy for mega/preview/value, masked to labeled decisions) with teacher forcing
on slot 2. Samples are weighted by player rating $w=\mathrm{clip}((r-1000)/300, 0.3, 1.5)$ and doubled for
Regulation M-C. Bo3 memory tokens are masked with probability 0.3 during training. Optimization uses AdamW
($\text{lr}=3\times10^{-4}$, $\beta=(0.9,0.95)$, weight decay 0.01, batch size 512, 500 warmup steps, cosine decay
to 10\%) for 6 epochs across three seeds (1.4 hours per seed on one RTX 4080 Super).

\paragraph{One-turn decision algorithm.}
\begin{figure}[h]
\centering
\fbox{\parbox{0.94\columnwidth}{\footnotesize
\textbf{Algorithm 1: Xatu One-Turn Decision}\\[2pt]
\textbf{Input:} Public state $s$, opponent record $\mathcal{R}$, stat bounds $\mathcal{B}$, network $f$, cover $c{=}0.5$, margin $m{=}0.05$, plausible threshold $\tau{=}0.2$.\\
1. Rebuild battle $B$ from $s$ (own spreads exact; opposing spreads from posterior filtered by $\mathcal{B}$).\\
2. Extract top-$k$ ($k{=}6$) joint actions $X$ (own view) and $Y$ (opponent view) from $f$; append any action in $\mathcal{R}(s)$ missing from $Y$.\\
3. \textbf{for} each pair $(i,j) \in X \times Y$ and random seed (2 normal; 8 in endgame $\le 6$ units):\\
\hspace*{1em} Simulate $(X_i, Y_j)$ for 1 turn in copy of $B$; settle forced replacements via mini-matrix values.\\
\hspace*{1em} Score leaf via exact outcome (if terminal) or $V_f$ (mixed 50/50 with $\le 6$-turn greedy rollout on 4 seeds in endgame). Average over seeds $\to P_{ij}$.\\
4. Solve zero-sum matrix $P$ by RM$^+$ (1{,}000 iterations, linear averaging) $\to (x, y)$.\\
5. Apply 3-layer back-off from $\mathcal{R}$ (Eq.~2) $\to y'$.\\
6. Form plausible set $\mathcal{J} = \{j : p_{\text{opp}}(j) \ge \tau \max_{j'} p_{\text{opp}}(j')\} \cup \mathcal{J}_{\text{seen}}$.\\
7. Score rows $u_r = (1-c)(Py')_r + c \min_{j\in\mathcal{J}} P_{rj} - \text{penalties}_r$.\\
8. Base pick: $r^* = \arg\max_r u_r$ if $\max_r u_r - u_0 > m$, else $0$.\\
9. If mixing active (v2: seen opp.; v3/v4: always), draw $r \in \{i : u_i \ge \max_r u_r - m_{\text{mix}}\}$ with probability $\propto x_i + 0.05/|\text{near}|$ ($m_{\text{mix}}{=}0.05$ in v2, $0.02$ in v3/v4).\\
10. \textbf{return} $X_{r^*}$ (or mixed $X_r$).
}}
\end{figure}

\paragraph{Back-off record and stat-point inference.}
Layer 1 keys on opponent ID, team sheet, active indices, 10\%-binned HP, status, stat stages, Protect/Mega flags,
fainted units, side conditions, and field (excluding turn number). Layer 2 replaces sheet indices with species
names (folding Mega forms to base species) and move indices with move names, translating retrieved actions to the
current sheet and dropping untranslatable entries. Layer 3 aggregates action-class counts (Protect, attack,
status/setup, switch; focus vs.\ split targets) across three scenes (turn 1, mid-game, last unit) and reweights the
opponent's prior by clipped frequency ratios ($[0.2, 5.0]$). For hidden stat points, each opposing unit maintains
the top-24 usage-statistics spreads for its species and nature; equal-priority turn order and pre-action KOs bound
Speed, while observed damage rolls eliminate incompatible attack/bulk spreads, keeping the highest-frequency
surviving spread across games and sets.

\paragraph{Proof of Proposition~1 (Safe-Exploitation Bound).}
Let $w(r) = \min_{j \in \mathcal{J}} P_{rj}$ and $\hat{w}(r) = \min_{j \in \mathcal{J}} \hat{P}_{rj}$. Because
$\|\hat{P}-P\|_\infty \le \varepsilon$, we have $|\hat{w}(r) - w(r)| \le \varepsilon$ for every row $r$. For any
opponent distribution $y^*$ placing probability at most $\delta$ outside $\mathcal{J}$ and $P \in [0,1]^{k\times k}$,
$(Py^*)_r \ge \sum_{j \in \mathcal{J}} y^*_j P_{rj} \ge (1-\delta)\,w(r) \ge w(r) - \delta$.
Under the cover + margin rule without penalties, the selected row $r^*$ satisfies
$\hat{u}_{r^*} \ge \max_r \hat{u}_r - m \ge \hat{u}_{r_{\text{safe}}} - m$. Expanding
$\hat{u}_r = (1-c)(\hat{P}y')_r + c\,\hat{w}(r)$ and rearranging yields
\begin{align*}
\hat{w}(r^*) &\;\ge\; \hat{w}(r_{\text{safe}}) - \frac{1-c}{c}\big[(\hat{P}y')_{r^*} - (\hat{P}y')_{r_{\text{safe}}}\big] - \frac{m}{c} \\
             &\;\ge\; \hat{w}(r_{\text{safe}}) - \frac{1-c}{c}\,G - \frac{m}{c}.
\end{align*}
Substituting $w(r^*) \ge \hat{w}(r^*) - \varepsilon$, $\hat{w}(r_{\text{safe}}) \ge w(r_{\text{safe}}) - \varepsilon$,
and $(Py^*)_{r^*} \ge w(r^*) - \delta$ gives $(Py^*)_{r^*} \ge w(r_{\text{safe}}) - \frac{1-c}{c}G - \frac{m}{c} - 2\varepsilon - \delta$. $\square$

\paragraph{Diagnostic horizon-myopia penalties.}
Subtracted from $u_r$ before the margin rule: (i) \emph{setup under threat}: $0.15\rho$ per slot using a
stat-boosting move while an opposing active unit has KO chance $\rho$; (ii) \emph{switching into a KO}:
$0.15\max(0, p_{\text{in}}-p_{\text{stay}})$ comparing incoming vs.\ outgoing KO probabilities under $y$; (iii)
\emph{idle Protect}: $0.05(1 - p/0.25)$ for protecting when KO chance $p<0.25$.

\paragraph{Data splits.}
Table~\ref{tab:splits} summarizes the leak-free set-hashed Bo3 data splits. BC-Main adds M-C/M-B/M-A Bo3 sets
uploaded between the BC-Base freeze (10/25) and the BC-Main cutoff (11/13) to \texttt{train} only (235{,}995 exported
Bo3 training games, 2.66M decisions), keeping \texttt{val}, \texttt{test}, and \texttt{test\_future} fixed.
\texttt{post-cutoff} holds 12{,}420 M-C Bo3 games uploaded after 11/13 (246{,}915 decision samples), unseen by both
BC-Base and BC-Main.

\begin{table}[h]
\centering\footnotesize
\setlength{\tabcolsep}{4pt}
\begin{tabular}{lrrrrr}
\toprule
Split & Sets & Games & M-A & M-B & M-C \\
\midrule
\texttt{train} (BC-Base) & 91{,}860 & 176{,}963 & 73{,}473 & 55{,}625 & 47{,}865 \\
\texttt{val} & 5{,}057 & 9{,}724 & 4{,}095 & 2{,}921 & 2{,}708 \\
\texttt{test} & 5{,}084 & 9{,}762 & 4{,}104 & 2{,}964 & 2{,}694 \\
\texttt{test\_future} & 5{,}649 & 12{,}392 & --- & --- & 12{,}392 \\
\texttt{post-cutoff} & --- & 12{,}420 & --- & --- & 12{,}420 \\
\bottomrule
\end{tabular}
\caption{Set-hashed Bo3 data splits. BC-Main adds post-freeze sets to \texttt{train} only (235{,}995 exported Bo3
games, 2.66M records); BC-Latest adds $\approx 20$k newer Bo3 games (2.89M records).}
\label{tab:splits}
\end{table}

\section{Reproducibility}
\label{app:repro}
\begin{table*}[t]
\centering\footnotesize
\setlength{\tabcolsep}{3pt}
\resizebox{\textwidth}{!}{%
\begin{tabular}{lccccl}
\toprule
game & simult. & hidden & chance & team chosen & AI that beat top players (its compute) \\
 & moves & info & & before play & \\
\midrule
Chess & -- & -- & -- & -- & Deep Blue, 1997 (480 custom chips) \\
Go & -- & -- & -- & -- & AlphaGo, 2016 (GPU clusters) \\
Poker (heads-up) & -- & \checkmark & \checkmark & -- & Libratus, 2017 (supercomputer) \\
StarCraft II & \checkmark & \checkmark & (\checkmark) & race & AlphaStar, 2019, Grandmaster (32 TPUs${\times}$44 days) \\
Hearthstone & -- & \checkmark & \checkmark & decks & none reported \\
Dota 2 & \checkmark & \checkmark & \checkmark & heroes & OpenAI Five, 2019 (10 months self-play) \\
\textbf{Pok\'emon VGC} & \checkmark & \checkmark & \checkmark & 6, bring 4 & one team vs.\ a pro (VGC-Bench, 2026); Xatu: 12-6 (3 teams, 1.4 GPU-h) \\
\bottomrule
\end{tabular}%
}
\caption{Pok\'emon VGC among benchmark games in AI research, highlighting its combination of simultaneous moves,
hidden information (stat spreads and which four of six are brought), stochasticity (damage rolls, accuracy,
secondary effects), and pre-game team selection; (\checkmark): minor.}
\label{tab:games}
\end{table*}

GXE on the server is computed from Glicko-1 $(r,\mathrm{RD})$ as
\[
\mathrm{GXE} = \frac{100}{1+10^{(1500-r)/\left(400\sqrt{1+q'(\mathrm{RD}^2+130^2)}\right)}},
\]
with $q' \approx 1.007\cdot10^{-5}$; it reproduces the server's GXE to 0.1 on every account page we read.

We will release the code (simulator bridge, search, evaluation queues, and analysis scripts), the
trained 4.6M-parameter checkpoint, the hashes that define the data splits, the configuration files and seeds of
every ladder run and simulator test, and the anonymized ladder and mirror-match logs. Training used one consumer
GPU for 1.4 hours per policy; search, every simulator evaluation, and all four ladder runs ran on one laptop's CPU.

\section{Adaptive Opponents on the Ladder}
\label{app:adaptive}

\paragraph{The protocol makes the agent a fixed target.} Each run is pre-registered: its configuration, team pool,
and length are fixed before the first set, and the client accepts every ladder match until the last set. We never
retune, choose opponents, or stop on a good streak. Opponents can do all of these, and our games are public (the
two bots we met most upload every game as a replay).

\paragraph{The pool is mostly repeat bots.} Table~\ref{tab:repeat} lists the opponents met most often in the v3 run
(anonymized). 171 of its 225 sets (76\%) were against just seven registered bots, the other 54 against 33 humans,
and 82\% against an opponent met before. Registered bots are matched with each other and with opted-in humans only,
so the bots' ladder is in effect a small league that plays itself many times a day.

\begin{table}[h]
\centering\footnotesize
\setlength{\tabcolsep}{3pt}
\begin{tabular}{lrccc}
\toprule
opp. & sets & our W-L & their Elo & sixes \\
\midrule
B1 & 69 & 43-26 & 1420 $\to$ 1448 & 13 \\
B2 & 24 & 17-7 & 1219 $\to$ 1278 & 19 \\
B3 & 24 & 12-12 & 1466 $\to$ 1504 & 20 \\
B4 & 23 & 19-4 & 1209 $\to$ 1151 & 2 \\
B5 & 21 & 18-3 & 1120 $\to$ 1237 & 2 \\
B6 & 9 & 6-3 & 1538 $\to$ 1418 & 1 \\
U1 & 8 & 1-7 & 1124 $\to$ 1434 & 1 \\
\bottomrule
\end{tabular}
\caption{The most frequent opponents of the v3 run (225 sets). B: registered bots; U1: not registered, an AI by its
name. Their Elo at the first and last set; sixes: different teams they brought.}
\label{tab:repeat}
\end{table}

\paragraph{The strongest opponent and offline adaptation.} B3 appeared late in the v3 run, brought 20 different teams
in 24 sets, and is the only frequent opponent we did not beat (12--12) while its rating rose from 1466 to 1504. The
run's local trough (sets 180--200, 0.35 over that 20-set window) was 0--4 against B3 and 3--5 against B1; v3 then
won 0.75 of its last 20 sets. Meanwhile, U1's rating rose by 310 points over the eight sets it played us (winning
seven), and B6 met us nine times in one day with the exact same team (minute from first set):

\begin{center}\footnotesize
\setlength{\tabcolsep}{3pt}
\resizebox{\columnwidth}{!}{%
\begin{tabular}{lccccc|cccc}
\toprule
set & 1 & 2 & 3 & 4 & 5 & 6 & 7 & 8 & 9 \\
minute & 0 & 42 & 53 & 64 & 78 & 220 & 231 & 245 & 330 \\
our result & W & W & W & W & W & L & W & L & L \\
\bottomrule
\end{tabular}%
}
\end{center}

\noindent B6 lost five straight sets in 78 minutes, did not meet us for 139 minutes, and returned with the same
team to win three of the next four—illustrating that opponents can analyze public replays and update play offline
between meetings while a frozen agent cannot.

\paragraph{On average the agent holds up.} Raw first meetings in v3 look higher than rematches (0.78, 40 sets, vs.\
0.64, 185 sets), but repeat opponents are stronger (mean Elo 1327 vs.\ 1229): relative to Elo-expected rates, the
margins are $+0.15$ vs.\ $+0.03$. Within the ten opponents met 3+ times there is no decline over meetings (7/10,
4/10, 13/19, 14/28, and 84/122 for meetings 1, 2, 3--4, 5--8, and 9+). A repeat opponent keeping its team was
beaten about as often (0.67, 58 sets) as one that switched (0.63, 127 sets).

\paragraph{The top of the ladder is thin.} Above Elo 1500 we were matched mostly with lower-rated opponents (mean
1309 in v2/v3, 1318 in v4). Table~\ref{tab:glicko} shows Glicko-1 payoffs at $1684\pm25$: against a 1450 opponent,
nearly four wins are needed to offset one loss, causing ratings to plateau even at a 70\% win rate.

\begin{table}[h]
\centering\footnotesize
\begin{tabular}{rcccc}
\toprule
opponent & expected & win & loss & wins per loss \\
\midrule
1450 & 0.79 & $+0.7$ & $-2.8$ & 3.8 \\
1550 & 0.68 & $+1.1$ & $-2.4$ & 2.1 \\
1650 & 0.55 & $+1.6$ & $-1.9$ & 1.2 \\
1700 & 0.48 & $+1.9$ & $-1.7$ & 0.9 \\
\bottomrule
\end{tabular}
\caption{One set in Glicko-1 at $1684\pm25$ against an opponent at RD 40 (standard Glicko-1 update).}
\label{tab:glicko}
\end{table}

\section{Ladder Breakdowns (v2 and v4) and Within-Set Recovery}
\label{app:breakdown}
\begin{table}[t]
\centering\footnotesize
\setlength{\tabcolsep}{3pt}
\begin{tabular}{lccc}
\toprule
v2 run, 225 sets & $n$ & won & Elo-expected \\
\midrule
opponent is human / bot & 98 / 126 & .663 / .619 & .601 / .584 \\
first meeting & 67 & .746 & .642 \\
met before & 158 & .595 & .571 \\
\quad same team as last time & 104 & .538 & --- \\
\quad another team & 54 & .704 & --- \\
opponent rated $<$1200 & 70 & .886 & .775 \\
\quad 1200--1299 & 29 & .586 & .660 \\
\quad 1300--1399 & 54 & .611 & .565 \\
\quad 1400--1499 & 49 & .388 & .449 \\
\quad $\geq$1500 & 23 & .565 & .317 \\
\bottomrule
\end{tabular}
\caption{The v2 run broken down. Elo-expected: the mean over sets of the win chance the two ratings imply.
Human or bot by the server's account group (registered bots); one opponent whose page could not be read (1 set) is
left out of that row.}
\label{tab:breakdown}
\end{table}

\paragraph{v2 breakdown.} Table~\ref{tab:breakdown} breaks down the v2 run. Opted-in humans and registered bots
were similarly rated (mean 1315 and 1305), and Xatu outperformed Elo expectations against both ($+6.3$ and
$+3.5$\pp) and against opponents rated $\ge 1500$ ($+25$\pp). Within the 14 opponents met 3+ times there is no
decline across meetings (8/14, 9/14, 12/22, 10/17, 58/97 for meetings 1, 2, 3--4, 5--8, 9+). At 162 sets, teams
with a rare Pok\'emon ($<5\%$ of training games) were beaten well above expectation ($+12$ to $+23$\pp), while
all-common meta teams were near expectation ($+2$\pp, 131 sets).

\paragraph{v4 breakdown and Thompson-sampling team choice.} Table~\ref{tab:v6break} breaks down the 225-set v4 run
(played over 24 hours; 170--55 official server record, 169--56 in parsed battle logs due to one forfeit without a
saved log). Win rate was stable across all five 45-set blocks (75.6\%, 75.6\%, 77.8\%, 73.3\%, 73.3\%) and reached
\textbf{81.2\%} [72.3\%, 87.8\%] against repeat opponents bringing the same team ($n{=}96$). Across the five-team
pool, discounted Thompson sampling shifted probability mass away from lower-performing rosters toward the two
strongest teams—Sand (81.0\%, 51/63) and fresh2 (77.9\%, 53/68)—which together accounted for 58\% of all sets.
Compared to the counterfactual uniform average across the five teams (73.86\%), the empirical bandit allocation
gained $+1.70$\pp. In a 2{,}000-trial vectorized Monte Carlo replay (225 sets/trial) using v4's exact bandit
hyperparameters (decay $0.98$, probability clamp $[0.06, 0.40]$), discounted Thompson sampling beat uniform
selection by $+1.10$\pp\ (SE $0.09$\pp; $0.7498$ vs.\ $0.7388$) under stationary rates and by $+0.69$\pp\
(SE $0.10$\pp; $0.7306$ vs.\ $0.7237$) when the top team suffered a $-15$\pp\ mid-run counter at set 113.

\begin{table}[h]
\centering\footnotesize
\setlength{\tabcolsep}{3pt}
\resizebox{\columnwidth}{!}{%
\begin{tabular}{lccc}
\toprule
v4 run (225 sets) & $n$ & won & Elo-exp. / note \\
\midrule
first meeting / met before & 30 / 195 & .800 / .744 & .664 / .711 \\
\quad repeat, same team & 96 & \textbf{.812} & [0.72, 0.88] \\
\quad repeat, another team & 99 & .677 & [0.58, 0.76] \\
five 45-set blocks & 45 ea. & .756--.778--.733 & no decay \\
\midrule
\multicolumn{4}{l}{\emph{Thompson-sampling five-team pool (sets drawn, W--L, rate)}} \\
\quad Sand (\texttt{final-sand}) & 63 & .810 & 51--12 (end $p{=}.40$) \\
\quad \texttt{fresh2} & 68 & .779 & 53--15 (mid $p{=}.40$) \\
\quad Balanced (\texttt{cand2}) & 38 & .711 & 27--11 \\
\quad Rain (\texttt{new1}) & 27 & .704 & 19--8 \\
\quad \texttt{ladder} & 29 & .690 & 20--9 \\
\bottomrule
\end{tabular}%
}
\caption{Breakdown of the 225-set v4 run (top: parsed logs, $n{=}225$; bottom: official JSONL set record, 170--55).
Thompson sampling dynamically concentrated 58\% of draws on the two highest-winning teams.}
\label{tab:v6break}
\end{table}

\paragraph{Within-set recovery trajectories.} Table~\ref{tab:setcurve} reports game-by-game Bo3 recovery from saved
logs across the three 225-set runs and the expert mirror study. Across successive versions, both game-2 recovery
after losing game 1 ($49.4\% \to 51.9\% \to 59.4\%$) and full-set comeback rate after losing game 1
($25.3\% \to 38.0\% \to 40.6\%$) climbed steadily.

\begin{table}[h]
\centering\footnotesize
\setlength{\tabcolsep}{3pt}
\resizebox{\columnwidth}{!}{%
\begin{tabular}{lcccc}
\toprule
Run & Game 1 & Game 2 & G2 after G1 loss & Set after G1 loss \\
\midrule
v2 (ladder) & .638 & .606 & .494 (39/79) & .253 (20/79) \\
v3 (ladder) & .646 & .610 & .519 (41/79) & .380 (30/79) \\
v4 (ladder) & .714 & .679 & \textbf{.594} (38/64) & \textbf{.406} (26/64) \\
Experts (v2) & .579 & .632 & .375 (3/8) & .250 (2/8) \\
\bottomrule
\end{tabular}%
}
\caption{Within-set win rates from saved Bo3 game logs (sets with at least two logged games; expert logs include
the one replayed wrong-format set).}
\label{tab:setcurve}
\end{table}

\section{Simulator Comparisons: v1, v2, and v3 Across Teams}
\label{app:v5sim}
\begin{table}[t]
\centering\footnotesize
\setlength{\tabcolsep}{2.5pt}
\resizebox{\columnwidth}{!}{%
\begin{tabular}{lcccccc}
\toprule
 & bc & lad & P & H & learn & mean \\
\midrule
v1 & .870 & .694 & .662 & .715 & .613 & .711 \\
+ exact end, posterior, mixing & .873 & .697 & .665 & .730 & .660 & .725 \\
+ settle, switch search (v2) & \textbf{.893} & \textbf{.719} & .665 & \textbf{.745} & \textbf{.662} & \textbf{.737} \\
\bottomrule
\end{tabular}%
}
\caption{The v2 configuration against v1's, same pairs and seeds (bc, lad: 3 seeds; P, H, learn: 2). Rule fixed
before the run: mean not below v1's and no column more than 3\pp\ below.}
\label{tab:v4}
\end{table}

\begin{table}[h]
\centering\footnotesize
\setlength{\tabcolsep}{4pt}
\begin{tabular}{llccccc}
\toprule
team & & meta & P & learn & bc & score \\
\midrule
Sand & v2 & .619 & .642 & .688 & .908 & .681 \\
 & v3 & .625 & .692 & .681 & .888 & .696 \\
Balanced & v2 & .597 & .608 & .619 & .931 & .654 \\
 & v3 & .684 & .677 & .604 & .912 & .704 \\
Rain & v2 & .684 & .788 & .735 & .927 & .765 \\
 & v3 & .688 & .754 & .769 & .938 & .761 \\
\midrule
all & v2 & .633 & .679 & .681 & .922 & .700 \\
 & v3 & \textbf{.666} & \textbf{.708} & .685 & .913 & \textbf{.720} \\
\bottomrule
\end{tabular}
\caption{v2 and v3 against the same opponents on fresh seeds across all three core teams (Bo3 set win rate; meta
pool 160 pairs, Bot-P emulator 130, learning opponent 26 series of 10 sets, bc 130 per team; score weights 0.35,
0.35, 0.15, 0.15). v3 uses 1760+ spreads for Balanced, as on the ladder. Descriptive: no decision used it.}
\end{table}

\paragraph{Per-team breakdown of game-theoretic baselines (Table~4a of the paper).}
Table~\ref{tab:baselines_teams} disaggregates the 5{,}040-set comparison of Table~4(a) across Sand, Balanced, and
Rain. Both the bundled adaptation drop (\textbf{No-Adaptation}: $-7.0$\pp\ on Sand, $-14.1$\pp\ on Balanced,
$-6.0$\pp\ on Rain) and the advantage over \textbf{Pure Nash} ($-7.2$\pp\ on Sand, $-15.0$\pp\ on Balanced,
$-7.1$\pp\ on Rain) hold consistently across every archetype.

\begin{table}[h]
\centering\footnotesize
\setlength{\tabcolsep}{3pt}
\begin{tabular}{llcccc}
\toprule
Team & Arm & lad & P & learn & mean \\
\midrule
Sand & \textbf{Xatu v3} & \textbf{.850} & .730 & .720 & .767 \\
 & No-RM$^+$ & .775 & \textbf{.760} & \textbf{.790} & \textbf{.775} \\
 & RNR ($p{=}0.5$) & .787 & .720 & .740 & .749 \\
 & No-Cover & .762 & .670 & .760 & .731 \\
 & No-Adaptation & .800 & .620 & .670 & .697 \\
 & Pure Nash & .725 & .670 & .690 & .695 \\
\midrule
Balanced & \textbf{Xatu v3} & \textbf{.800} & \textbf{.700} & .670 & .723 \\
 & No-RM$^+$ & .750 & \textbf{.700} & \textbf{.720} & \textbf{.723} \\
 & RNR ($p{=}0.5$) & .738 & \textbf{.700} & .510 & .649 \\
 & No-Cover & .713 & .660 & .590 & .654 \\
 & No-Adaptation & .675 & .550 & .520 & .582 \\
 & Pure Nash & .650 & .610 & .460 & .573 \\
\midrule
Rain & \textbf{Xatu v3} & .775 & .770 & .750 & .765 \\
 & No-RM$^+$ & .838 & .730 & \textbf{.770} & .779 \\
 & RNR ($p{=}0.5$) & \textbf{.850} & \textbf{.800} & \textbf{.770} & \textbf{.807} \\
 & No-Cover & .750 & .740 & .700 & .730 \\
 & No-Adaptation & .775 & .680 & .660 & .705 \\
 & Pure Nash & .713 & .690 & .680 & .694 \\
\bottomrule
\end{tabular}
\caption{Per-team breakdown of the 5{,}040-set controlled comparison (80 sets vs.\ lad, 100 vs.\ P, 100 vs.\ learn
per cell; endgame rollouts off for all arms).}
\label{tab:baselines_teams}
\end{table}

\paragraph{Domain-independent synthetic matrix-game protocol (Table~4b of the paper).}
Each of $B{=}1{,}500$ independent games lasts $T{=}10$ turns; at each turn $t$, a fresh true payoff matrix
$P_t \in [0,1]^{6\times 6}$ is drawn from $\mathrm{Uniform}(0.20, 0.80)$, row 0 (modeling the cloned prior action)
receives $+0.05$, and each alternative row $r \in \{1,\dots,5\}$ exposes one random plausible counter-column
$j \in \{0,\dots,3\}$ penalized by $-0.30$ (modeling asymmetric tactical counter-play). Opponent prior probabilities
are $(0.36, 0.25, 0.17, 0.12, 0.07, 0.03)$, so columns $0..3$ form the plausible set $\mathcal{J}$ under $\tau{=}0.2$.
The agent observes noisy estimates $\hat{P}_t = \mathrm{clip}(P_t + \mathcal{N}(0, 0.10^2), 0, 1)$ and runs 150
iterations of RM$^+$. Three opponent types are evaluated on true payoff $P_t$: (i) \emph{True-Nash}, playing the
exact RM$^+$ equilibrium of $P_t$; (ii) \emph{Plausible-BR}, playing the worst plausible counter against our chosen
row with probability $0.4$ and True-Nash otherwise; and (iii) \emph{Prior-Shift}, playing a shifted behavioral
distribution $(0.15, 0.30, 0.30, 0.20, 0.03, 0.02)$. All five decision rules run on identical matrices and noise
realizations.

\section{Ladder Rankings of the v2 and v3 Runs}
\label{app:shots}
\begin{figure}[h]
\centering
\includegraphics[width=0.8\columnwidth]{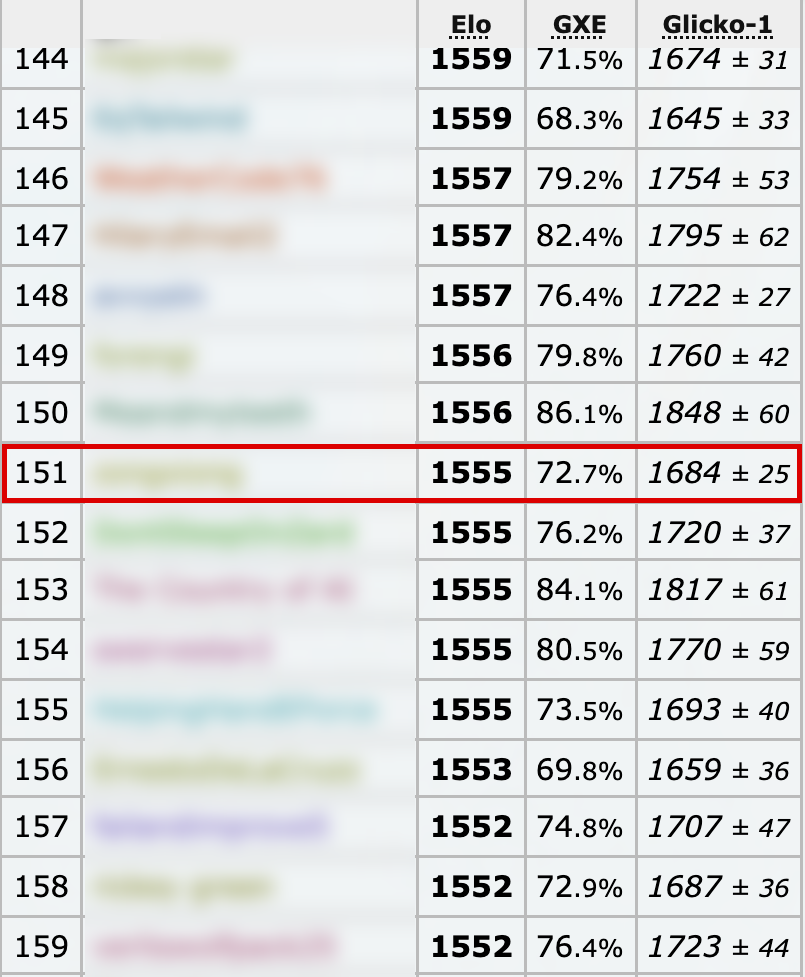}\\[1mm]
{\footnotesize (a) v3, right after its 225th set: rank 151, Elo 1555, GXE 72.7\%, Glicko-1 $1684\pm25$ (150--75).}\\[2mm]
\includegraphics[width=0.8\columnwidth]{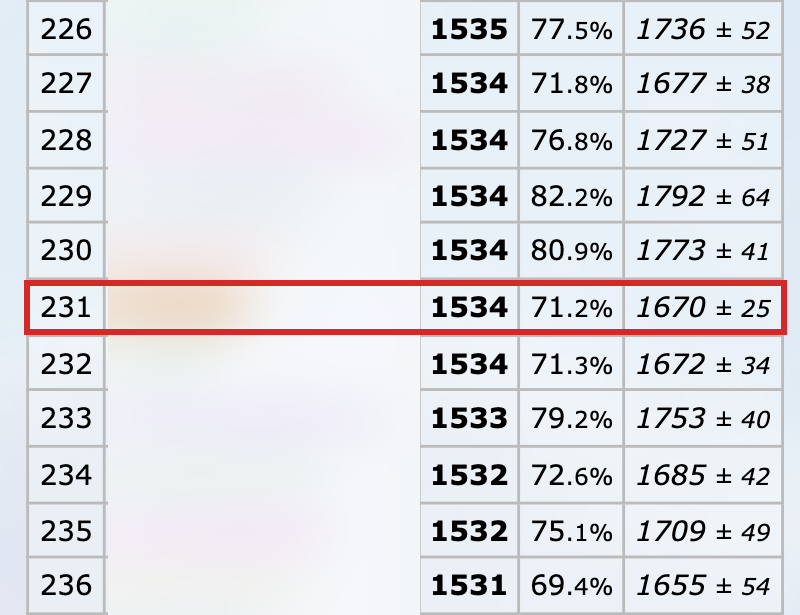}\\[1mm]
{\footnotesize (b) v2, right after its 225th set: rank 231, Elo 1534, GXE 71.2\%, Glicko-1 $1670\pm25$ (144--81).}
\caption{The public M-C Bo3 ladder with registered bots shown, our account boxed in red, captured immediately
after the pre-registered 225th set. Names blurred for review.}
\end{figure}

\section{Changes Tested and Not Kept}
\label{app:negative}
\begin{table}[t]
\centering\footnotesize
\setlength{\tabcolsep}{2.2pt}
\resizebox{\columnwidth}{!}{%
\begin{tabular}{lp{3.9cm}}
\toprule
Change & Result \\
\midrule
self-play PPO from BC-Base & 51.5\% [46.6, 56.4] vs.\ BC-Base \\
expert iteration & 68.3\% vs.\ 76.7\% for BC + search \\
Bo1 games, sheets in hindsight & NLL $+0.003$ on M-C; sim.\ $-0.2$\pp \\
rating-conditioned policy & below the base at every rating \\
cover at team preview (0.3 / 0.5) & $+0.3$ / $-0.1$\pp \\
uniform mixing vs.\ met opponents & $-2.8$\pp\ vs.\ learn \\
covering KO / redirect replies & $-1.7$\pp\ (2 teams; one $+2.0$, one $-5.4$) \\
more back pairs at preview & $-4.2$ / $-4.4$\pp\ (3 teams) \\
cover over the top 2/3/4 replies & $-1.7$ / $-2.5$ / $-2.0$\pp\ (lad) \\
\bottomrule
\end{tabular}%
}
\caption{Changes tested and not kept (rules fixed before each test); eleven smaller ones in Table~\ref{tab:negative-more}.}
\label{tab:negative}
\end{table}

\begin{table}[t]
\centering\footnotesize
\setlength{\tabcolsep}{2.2pt}
\resizebox{\columnwidth}{!}{%
\begin{tabular}{lp{3.9cm}}
\toprule
Change & Result \\
\midrule
Protect tax 0.02 / 0.04 per row & $-1.5$\pp\ (2 teams) / $-0.6$\pp\ (score) \\
lower cover 0.3 / 0.4 & $-1.6$ / $-1.5$\pp; Protect share unchanged \\
stronger idle-Protect penalty & $-2.4$\pp\ (score) \\
two-turn endgame search & $+0.1$\pp\ (2{,}000 games) \\
margin 0.02 / 0.1 / 0.15 & lad no better; bc falls with the margin \\
adaptive cover when behind & $-0.3$ / $-0.4$\pp \\
coarse history (same four) & no gain; $-1.3$/$-2.2$\pp\ elsewhere \\
common random numbers in cells & below its rule's bar \\
tempo-denial penalty & $\pm0.4$\pp \\
sacrifice exemptions & $+0.2$\pp \\
Defiant/Competitive penalty & $+0.4$\pp\ on targeted teams \\
\bottomrule
\end{tabular}%
}
\caption{More changes tested and not kept (rules fixed before each test).}
\label{tab:negative-more}
\end{table}

\end{document}